\pdftrailerid{}
\documentclass[letterpaper, 10 pt, conference]{ieeeconf}
\IEEEoverridecommandlockouts
\usepackage{cite}
\usepackage{amsmath,amssymb}
\usepackage{graphicx}
\usepackage{booktabs}
\usepackage{array}
\usepackage{url}
\usepackage{siunitx}
\usepackage{xcolor}

\usepackage[T1]{fontenc}
\begin{document}

\title{\LARGE \bf Specification Choices for Egocentric SLAM Capture Devices: A Replay Study}


\author{
  Shubhanshu Khatana$^{*}$ \quad
  Senthil Palanisamy$^{*}$ \quad
  Abhishek Anand$^{*}$ \\
  Satpal Singh Rathore$^{*}$ \quad
  Pratyush Patnaik$^{*}$ \quad
  Nishant Chandna$^{*}$ \\
  FPV Labs \\
  \texttt{contact@fpvlabs.ai}
}

\maketitle
\begingroup
\renewcommand\thefootnote{*}
\footnotetext{Equal contribution.}
\endgroup

\begin{abstract}
Head-worn egocentric capture devices track the wearer with visual-inertial odometry, the accuracy of which
depends on the device's specification: camera count and placement, field of view,
resolution, frame rate, inertial sensor quality, and synchronisation. We study these
specification choices by replaying recorded data from the
four-camera head-worn rig of the Monado SLAM Dataset, varying one specification
entry at a time (holding the physical optics and sensor fixed) so that scene and motion stay fixed, and we repeat every
entry but camera count on a second device, the Aria glasses of the Aria Digital Twin dataset. In all, the study rests on more than 1700 replay runs over
the three rigs of the two datasets and seven specification entries. We evaluate
with three trackers of different design (OKVIS2, Basalt, and OpenVINS) as a
robustness check, which separates entries whose effect is the same under every
estimator from entries whose effect depends on it. The contribution is methodological, not a new estimator: a replay protocol in which each tracker is
checked against a published number and a deliberately broken calibration before use, and we report
where it falls short. We find that camera count and synchronisation behave the same under
every estimator: adding this rig's side cameras lowers error, while synchronisation
errors, whether a few milliseconds of camera-to-IMU offset or a one-frame
camera-to-camera offset, increase the error or cause tracking loss. The remaining entries, overlapping views,
usable frame rate, inertial-noise tolerance, resolution, and the cheapest way to save
compute, depend on the estimator, so the best choice must be co-designed with the
software. Replay bounds the estimator-visible effect of a choice, the change in the information
reaching the tracker, not the full effect of physically different hardware.
\end{abstract}

\section{Introduction}

Head-worn capture devices record what a person sees and does, and they are
proliferating: egocentric video now trains robot policies~\cite{kareer2025egomimic}, augmented reality
has returned to the head, and camera glasses have arrived as a consumer form factor. All of them need the
wearer's six-degree-of-freedom head trajectory, which these
devices estimate with visual-inertial tracking: cameras bound drift, while the inertial sensor
carries the estimate through fast head rotation and makes scale observable~\cite{vinsmono}. Each device's
specification must be fixed before the hardware exists, yet few recordings come with ground truth
accurate enough to measure what those choices cost~\cite{monado,adt2023,lamaria2025}: the data that would inform the
decision is exactly the data that is scarce. This paper turns the accurate tracking data that does exist
into design guidance by replaying it, reusing scarce recordings across many specification choices
rather than recollecting for each. 

The novelty here is methodological, not a new estimator: earlier specification studies vary one axis under one
estimator, while we vary seven entries on fixed recordings, check every estimator against a published
number and a deliberately broken calibration before using it, and separate the conclusions
that hold under all three estimators from those that do not.   We take the four-camera head-worn rig of the Monado SLAM
Dataset~\cite{monado}, vary one entry at a time on the recorded data, and repeat
every sweep under three trackers of different design: OKVIS2~\cite{okvis2} and Basalt~\cite{basalt}, the two most
accurate systems by ATE in the dataset paper, and the filter OpenVINS~\cite{openvins}.

Our contributions are:
\begin{itemize}
\item \textbf{A replay protocol for the specification sheet}: one entry
      varied at a time on recorded data, with three trackers as a robustness
      check, each checked against a published number and on a deliberately
      broken calibration, which all three detect on the G2, across more than 1700 replay runs in total.
\item \textbf{Entries that behave the same under every estimator.} Four cameras reduce
      translation error against two wherever the tracker completes (every sequence under OKVIS2 and Basalt, seven of eight under OpenVINS), and both the camera-to-IMU offset
      and a one-frame camera-to-camera offset raise six-frame RTE under all three trackers.
\item \textbf{Entries whose effect depends on the estimator.} Overlap as insurance at cropped fields of view, the
      usable frame rate on fast motion, tolerance to inertial noise, the resolution knee (the point below
      which error grows) and the cheapest way to save compute all change with the estimator, so each must be co-designed
      with the software.
\end{itemize}

\section{Related Work}
\label{sec:related}

\paragraph{Visual-inertial estimators}
Keyframe optimisers (OKVIS2~\cite{okvis2}, ORB-SLAM3~\cite{orbslam3},
VINS-Mono~\cite{vinsmono}, Basalt~\cite{basalt}) re-linearise a window and marginalise the rest; the multi-state
constraint Kalman filter~\cite{msckf}, implemented in OpenVINS~\cite{openvins}, updates cloned poses in closed form. Where camera count has been varied, the
evidence is mixed. In simulation, error roughly halves from one camera to six at a
fixed number of features per camera, but three cameras only match one when the
total is fixed~\cite{mimcvins2021}; gains flatten once a third camera completes a
stereo pair, and on real data one camera was the most accurate, which its authors
suspect is extrinsic error~\cite{kuo2020multicam}; and on a hardware-synchronised
rig, a four-camera system with feature selection lowered mean relative pose error
over \SI{10}{\meter} by \SI{45}{\percent} against its own stereo
configuration~\cite{zhang2022budget}.
Closest to ours, a visual-only system on a hardware-synchronised wheeled rig
became more accurate with each overlapping camera added, from two to five, on all six of its main sequences~\cite{kaveti2023generic}; it too uses one estimator and no IMU, and is not head-worn.

\paragraph{Sensor configuration and design-space studies}
Single axes have been studied in isolation. A large field of view helps visual
odometry indoors~\cite{zhang2016fov}. Benchmarks hold the recording fixed and vary the pipeline, sweeping
resolution and frame rate against accuracy, CPU and memory~\cite{liu2024slamhive}; OASIS~\cite{kaveti2024oasis}
chooses how many sensors to place and where. None varies the specification of a
head-worn multi-camera rig on recorded data under several estimators, as we do.

\paragraph{Temporal calibration}
Camera-to-IMU time offsets are usually estimated and removed: offline~\cite{kalibr},
online in filters~\cite{li2014temporal} and optimisers~\cite{qin2018temporal},  and between cameras~\cite{mimcvins2021}. 

\paragraph{Datasets}
The common visual-inertial benchmarks carry two cameras~\cite{euroc,tumvi}; the
handheld multi-camera sets that do exist~\cite{zhang2023hilti} are not head-worn,
and egocentric glasses such as those of LaMAria~\cite{lamaria2025} carry two SLAM
cameras, as do those of ADT~\cite{adt2023}, our second dataset. 

\section{Experimental Design}
\label{sec:design}
Replay is the instrument: the recording fixes scene and motion, so a change in error beyond a
tracker's repeat spread (Sec.~\ref{sec:metrics}) can only come from the entry we vary.

\subsection{Datasets and sequences}
We use two public datasets. The primary one is the Monado SLAM
Dataset~\cite{monado}, whose main rig is the HP Reverb G2: four
\(640\times480\) global-shutter cameras at \SI{30}{\hertz}, each spanning
\SI{118}{\degree} horizontally, an IMU at \SI{1}{\kilo\hertz}, and Lighthouse
ground truth.  Two
cameras face forward and share about \SI{80}{\percent} of each one's view at
infinite depth; two face outward and share nothing. The same dataset's Valve Index, used only for the resolution axis,
is a two-camera rig at \SI{54}{\hertz} and \SI{8.02}{px/\degree} over \SI{119.7}{\degree}, against the G2's \SI{5.41}{px/\degree} and \SI{118.4}{\degree}: it starts above the knee the sweep locates, the G2 at it.

The second dataset is Aria Digital Twin (ADT)~\cite{adt2023}, recorded on Aria glasses: two
hardware-synchronised global-shutter \(640\times480\) SLAM cameras at \SI{30}{\hertz}, which share 33 to
\SI{40}{\percent} of their views, an IMU at \SI{1}{\kilo\hertz}, and motion-capture ground truth. We use eight apartment recordings of one device, chosen by name
before any run. Camera count is left out on ADT, whose glasses carry two cameras.

On the G2, the camera-count and arrangement comparisons use eight
sequences of \SIrange{96}{162}{\second} covering low light,
hand-centred motion, inspection and sudden movement. Design-space sweeps use two
sequences per axis: a slow inspection sequence paired with either a low-light
sequence (inertial noise, camera-to-IMU offset) or one with fast, sudden motion
(frame rate, camera-to-camera offset). The three cells of
Table~\ref{tab:headline7} (a \SI{5}{\milli\second} camera-to-IMU offset, the one-frame
camera-to-camera shift and \SI{15}{\hertz}) were also run on four further sequences, and
the offset also on the fast, sudden-motion sequence, giving seven sequences for the offset
and six for the other two.

\subsection{Trackers}
Every sweep is run under OKVIS2, OpenVINS and Basalt (the Monado fork), the last
with the dataset authors' own configuration. OpenVINS tracks 150 features per camera with two, three and four cameras and 600 with one. One further system, OpenMAVIS, serves the overlap check in
Sec.~\ref{sec:arrangement}.
All three trackers run causally, as in the dataset paper, without a real-time budget or loop
closure. OKVIS2 alone is run twice more on purpose: once with loop closure, to test whether the camera-count gain survives it (Sec.~\ref{sec:arrangement}), and once under a real-time budget, to price it (Sec.~\ref{sec:compute}). 

\subsection{Calibration}
The G2 is calibrated by the dataset authors~\cite{monado} with OpenCV's
eight-parameter rational model~\cite{opencvcalib}.  OpenVINS supports only radial-tangential and
Kannala-Brandt lenses~\cite{kb}; we fit a four-coefficient Kannala-Brandt model to
each camera's rational calibration, leaving \SIrange{0.11}{0.20}{px} of median
residual, and keep the focal length, principal point and extrinsics. 
On ADT, each image is resampled from Aria's fisheye model to a Kannala-Brandt
model fitted to it, using the recording's own online calibration, and each
tracker keeps its two-camera G2 configuration with only the calibration replaced.
Online calibration of extrinsics, intrinsics and time offset
is off in all three trackers, except in the OpenVINS runs of Sec.~\ref{sec:designspace}
that estimate the offset.

\subsection{Checking each tracker before trusting it}
Table~\ref{tab:gates} checks every tracker against a published number before any
sweep. Our relative translation error (RTE) and absolute trajectory error (ATE)
use the dataset paper's own definitions, so its per-sequence table is directly
comparable. To confirm that each check can fail, we also run it on a
calibration with one camera moved \SI{10}{\centi\meter}. OKVIS2 and Basalt reject
the broken calibration, whose ATE is 15 times the published value (RTE 10.6 to
12.5 times), and match the published values on every sequence but one: on the
low-light MGO01, OKVIS2's ATE is 2.4 times the published value, with two cameras as
with four, but its RTE, the metric our results use, is below the published value there as on the other three sequences, so the ATE miss does not enter our RTE-based results; Basalt matches
there to within \SI{0.1}{\percent}.
OpenVINS is not evaluated in the dataset paper, so it has no published G2 number to match; we check it on
EuRoC~\cite{euroc}, where it matches its authors' stereo number~\cite{openvins}, and on the broken calibration of the
G2 itself, which it detects: 4.26 times its own unbroken ATE with four cameras and 8.86 with two.
ADT has no published tracker results, so we compare each
tracker's ATE with that of Aria's own causal odometry on one recording: 3.05, 3.06 and \SI{8.52}{\centi\meter}
under OKVIS2, Basalt and OpenVINS. The broken calibration raises ATE 5.00 times under OKVIS2 and 4.69 under Basalt,
against the 5 we set before the runs.
Basalt misses that rule narrowly, and we report it as measured.

\begin{table}[t]
\caption{Known-answer checks, with all of each rig's cameras. A run passes when its ATE is
within twice the published value. The broken runs move one camera \SI{10}{\centi\meter}: detected when their ATE exceeds that bar, missed when it does not.}
\label{tab:gates}
\centering
\footnotesize
\setlength{\tabcolsep}{4pt}
\begin{tabular}{@{}llrrl@{}}
\toprule
 & & \multicolumn{2}{c}{ATE / RTE (cm)} & \\
\cmidrule(lr){3-4}
Tracker & Run & Ours & Published & Verdict \\
\midrule
OKVIS2   & MGO11          & 1.39 / 0.50 & 1.5 / 0.64 & pass \\
         & MGO05          & 1.91 / 0.48 & 1.8 / 0.58 & pass \\
         & MGO01          & 72.91 / 1.55 & 30.2 / 2.10 & fail \\
         & MGO13          & 56.67 / 1.99 & 75.0 / 2.67 & pass \\
         & MGO11, broken  & 22.43 / 6.81 & 1.5 / 0.64 & detected \\
Basalt   & MGO11          & 1.68 / 0.61 & 1.7 / 0.60 & pass \\
         & MGO05          & 2.99 / 0.42 & 3.0 / 0.42 & pass \\
         & MGO01          & 67.97 / 2.30 & 68.0 / 2.30 & pass \\
         & MGO13          & 68.41 / 2.57 & 68.3 / 2.58 & pass \\
         & MIO05 (Index)  & 3.42 / 0.32 & 3.4 / 0.33 & pass \\
         & MGO11, broken  & 26.18 / 7.49 & 1.7 / 0.60 & detected \\
\bottomrule
\end{tabular}
\end{table}

\subsection{Perturbations}
\label{sec:perturbations}
Every entry is varied alone on the recorded data (one combined step aside,
Sec.~\ref{sec:decisions}), so scene and trajectory are identical by construction.
Where a real lens or sensor would differ, we note it with the axis. The perturbations are:
\begin{enumerate}
\item \emph{Camera count and arrangement:} subsets of the
      four physical cameras, front cam0--cam1 and side cam2--cam3. 
\item \emph{Field of view:} each image is cropped about the principal point,
      which narrows the usable field of view while leaving the physical lens
      untouched.
\item \emph{Resolution and sensor noise:} resolution is lowered by
      area-averaged downsampling at fixed field of view, with intrinsics and every
      pixel-denominated tracker setting scaled to match, which lowers the usable
      angular resolution at the native sensor noise level; sensor noise is added in
      linear intensity to bring the image to a chosen peak signal-to-noise ratio (SNR)
      at full scale, the trackers' pixel-noise settings unchanged.
\item \emph{Frame rate:} frames are dropped and every tracker setting is left unchanged.
\item \emph{IMU noise and rate:} white noise of a set density is added, and each tracker's
      noise model is raised to match, as
      \(\sqrt{\sigma_0^2+\sigma_{\text{injected}}^2}\) over its own default
      \(\sigma_0\); a gyro bias random walk is added the same way, its random-walk parameter matched. The rate is lowered by averaging consecutive samples; OpenVINS and Basalt are told the new rate, while OKVIS2 needs no rate, as it integrates IMU measurements whenever they arrive.
\item \emph{Camera-to-IMU offset:} the image clock is shifted against the inertial clock.
\item \emph{Camera-to-camera offset:} one camera is shown the frame it captured one period
      later, with timestamps untouched, so the tracker is told two images are
      simultaneous when they are \SI{33}{\milli\second} apart.
\end{enumerate}

\subsection{Metrics and statistics}
\label{sec:metrics}
RTE is the relative translation error over six frames without alignment, the
dataset paper's definition. For frame rate we instead score every rate over the
same \SI{0.4}{\second}, because a six-frame window lengthens as frames are dropped. ATE uses SE(3) Umeyama alignment~\cite{umeyama}. A run is lost, not scored, if it strays more than \SI{5}{\meter} from the prefix-aligned ground truth, covers less than
\SI{95}{\percent} of the sequence, has no score, or has an RTE above \SI{50}{\centi\meter}; every table and figure applies this rule, which on ADT drops OpenVINS's unperturbed run
on one recording (\SI{94.98}{\percent} covered), so OpenVINS's ADT ratios use seven. Error comparisons are paired by sequence and reported as win counts with medians; we make no significance claims.
Each tracker is normalised to its own unperturbed run (its baseline), so we compare how the
trackers respond, never which is more accurate. Repeating the unperturbed run
changes RTE by at most \SI{9.2}{\percent} under OKVIS2 (two to five repeats on
each of eight sequences) and \SI{0.8}{\percent} under Basalt (three repeats on each
of two), and by up to \SI{0.7}{\percent} under OpenVINS between reruns (\SI{4.0}{\percent} for its one-camera arm); OKVIS2's is \SI{11.7}{\percent} over the eight ADT recordings,
where Basalt's reruns differ by up to \SI{2.0}{\percent}. We treat a
ratio within a tracker's spread (largest over smallest repeat, minus one) of 1 as
no change.
Each OKVIS2 design-space point is the median of three runs, a lost run ranking above
any finite one, so a point is lost once two of its runs are. 

\begin{figure*}[t]
\centering
\includegraphics[width=0.70\textwidth]{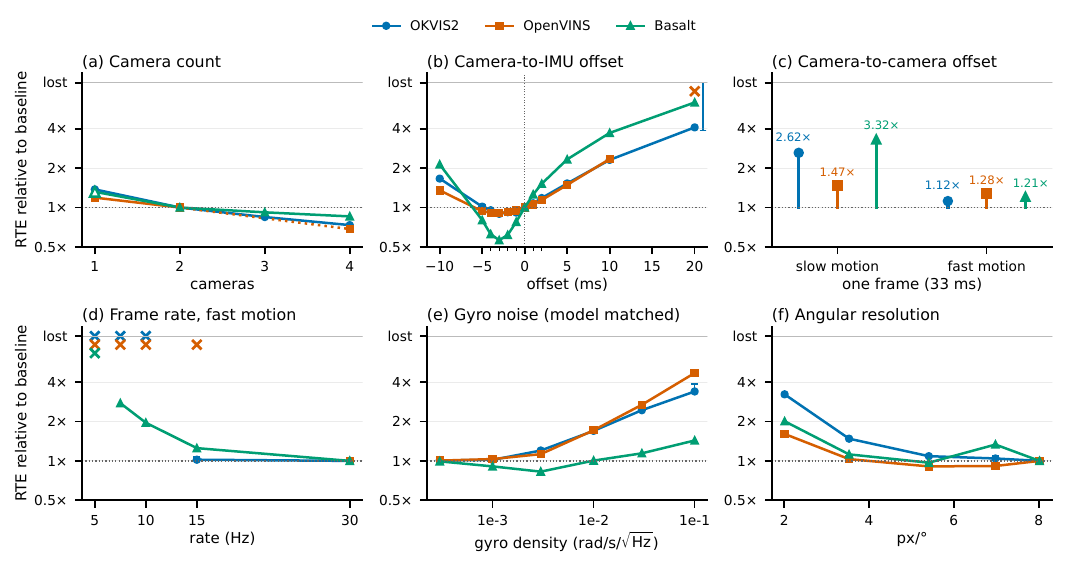}
\caption{The specification sheet under three trackers. Each tracker's RTE is
divided by its own unperturbed run on the same sequence; a cross in the band above each panel is a lost track, one row per tracker (Sec.~\ref{sec:metrics}). (a) Camera count: median ratio to two cameras where both tracked (sequences in
Table~\ref{tab:count}; hollow: fewer than three sequences);
(b) Camera-to-IMU offset, slow
sequence; negative offsets move the camera clock earlier. (c) One camera shown its frame one period late. (d) Frame rate on the fast sequence only, scored over a fixed \SI{0.4}{\second}; the slow sequence is in Sec.~\ref{sec:designspace}. (e) Injected gyro noise, noise
models matched, slow sequence. (f) Angular resolution on the
Valve Index, downsampled at native sensor noise, slow sequence. In (b)--(f), OKVIS2 points are medians of three runs and
bars span them (in (c) less than \SI{5}{\percent}, hidden by the stems); a bar
ending in a caret means one run was lost. OpenVINS points are single runs (reruns differ by up to \SI{4.0}{\percent}) and Basalt's repeat spread is \SI{0.8}{\percent}, so neither carries bars.}
\label{fig:designspace}
\end{figure*}

\section{Camera Count and Arrangement}
\label{sec:arrangement}

\subsection{More cameras lower error wherever the tracker completes}
Adding the G2's two side cameras to its two front cameras is more accurate than the
front pair alone under every tracker, on every sequence the tracker completes (we vary
count and placement together on this one rig; Sec.~\ref{sec:limitations}), but how much they help depends on the tracker
(Fig.~\ref{fig:designspace}a, Table~\ref{tab:count}). Under every tracker the
gain is larger in absolute trajectory error than in relative error. Only OpenVINS loses a sequence: with its two-camera run's per-camera budget (150 tracked and 25 initialisation
features), it completes 7 of 8 sequences with four cameras; the fast sequence diverges after an
on-time start, and two cameras track it.

The gain persists, somewhat smaller, with loop closure under OKVIS2. The gain is not an artefact of the pair we start from: under OKVIS2 at the natural budget, four
cameras beat the front pair on 13 of 13 sequences (median 0.69), the cam0--cam2 pair on 8 of 8 (0.68),
the cam0--cam3 pair on 8 of 8 (0.67) and the non-overlapping side pair on 8 of 8 (0.77), and three
cameras beat the front pair whichever camera is added (13 of 13, 8 of 8, 7 of 8 and 7 of 8). The gain is not simply a matter of detecting more features. Under every tracker it survives, on every sequence completed, when the
tracker's two-camera feature budget is held fixed and split across cameras; the budget equalises features but not inlier
matches, so this rules out feature count as the whole explanation but not every
part of it. That budget is about 330 keypoints for OKVIS2, 300 tracked features for OpenVINS and 216 detection cells
for Basalt.
\begin{table}[t]
\caption{Camera count, medians of all runs over MGO01--06, 13 and 14. Ratios are medians of paired ratios to each tracker's own two-camera run. Natural: every camera at OKVIS2's default detection budget; matched: each tracker's two-camera total split evenly across the cameras (Sec.~\ref{sec:arrangement}). 
 Loop closure: OKVIS2 with final
bundle adjustment, without MGO14.  (n): sequences tracked, where fewer than eight; n/a: OpenVINS and Basalt have no loop closure.}
\label{tab:count}
\centering
\footnotesize
\setlength{\tabcolsep}{4pt}
\begin{tabular}{@{}lrrrrr@{}}
\toprule
 & \multicolumn{2}{c}{OKVIS2 RTE (cm)} & \multicolumn{3}{c}{Ratio to 2 cameras} \\
\cmidrule(lr){2-3}\cmidrule(l){4-6}
Cameras & natural & matched & OKVIS2 & OpenVINS & Basalt \\
\midrule
1 & 3.03\,(4) & 2.44\,(3) & 1.38\,(4) & 1.18\,(6) & 1.24\,(2) \\
2 & 2.05 & 2.31 & 1 & 1 & 1 \\
3 & 1.76 & 1.92 & 0.85 & 0.79\,(7) & 0.93 \\
4 & 1.46 & 1.64 & 0.73 & 0.68\,(7) & 0.86 \\
\bottomrule
\end{tabular}

\vspace{3pt}

\begin{tabular}{@{}lrrr@{}}
\emph{Two to four cameras} & OKVIS2 & OpenVINS & Basalt \\
\midrule
Completed, two cameras & 8/8 & 8/8 & 8/8 \\
Completed, four cameras & 8/8 & 7/8 & 8/8 \\
Four cameras beat two & 8/8 & 7/7 & 8/8 \\
Four beat two, matched budget & 8/8 & 7/7 & 8/8 \\
ATE ratio, four to two & 0.43 & 0.54 & 0.74 \\
Four beat two, loop closure & 7/7 & n/a & n/a \\
RTE / ATE ratio, loop closure & 0.82/0.53 & n/a & n/a \\
Same sequences, no loop closure & 0.73/0.46 & n/a & n/a \\
\midrule
One-camera runs lost & 6/21 & 2/8 & 8/10 \\
\bottomrule
\end{tabular}
\end{table}

\begin{table}[!t]
\caption{Overlap and field of view on the G2. The front pair overlaps \SI{80}{\percent}, the side pair not at all; OKVIS2 ran up to three times per sequence, the others once.}
\label{tab:overlap}
\centering
\footnotesize
\setlength{\tabcolsep}{4pt}
\begin{tabular}{@{}lccc@{}}
\toprule
 & OKVIS2 & OpenVINS & Basalt \\
\midrule
\multicolumn{4}{@{}l}{\emph{Each cell: front pair, then side pair}} \\
Runs lost, \SI{118}{\degree} & 0/17, 2/14 & 0/6, 2/6 & 0/8, 0/8 \\
Runs lost, \SI{70}{\degree} & 1/13, 13/14 & 2/6, 3/6 & 0/8, 0/8 \\
Sequences lost, \SI{70}{\degree} & 1/7, 7/7 & 2/6, 3/6 & 0/8, 0/8 \\
\addlinespace[3pt]
\multicolumn{4}{@{}l}{\emph{Side pair against front pair}} \\
Sequences with lower RTE, \SI{118}{\degree} & 5/7 & 3/4 & 3/8 \\
\addlinespace[3pt]
\multicolumn{4}{@{}l}{\emph{Cropping the front pair, \SI{70}{\degree} against \SI{118}{\degree}}} \\
Sequences with higher RTE & 6/6 & 4/4 & 8/8 \\
RTE ratio & 1.53 & 1.28 & 1.16 \\
\bottomrule
\end{tabular}
\end{table}

\subsection{Overlap as insurance is a property of one tracker}
At the native field of view, overlap between the two cameras makes no detectable
difference to accuracy (Table~\ref{tab:overlap}).  This is no detectable effect at this rig's coverage, not evidence of none. Once the field of view is narrowed by cropping, which reduces coverage but not the lens's distortion or light-gathering (Sec.~\ref{sec:perturbations}), OKVIS2 loses the non-overlapping pair and keeps the overlapping one. \SI{70}{\degree} is a crop of the native lens, not a narrower lens; Sec.~\ref{sec:sweeps} restores the lens's edge darkening. At the
native width both pairs track almost everywhere; cropped to \SI{70}{\degree}, the
side pair is lost on every sequence and the front pair on only one. 

 The other two trackers do not depend on overlap in this way, but an initialiser
that builds its map from stereo matches cannot start without it. At
\SI{70}{\degree} OpenVINS loses the two pairs about equally often, and Basalt
loses neither at any width. A fourth design, MAVIS~\cite{mavis}, we run as
OpenMAVIS, a public re-implementation of it on ORB-SLAM3~\cite{orbslam3} (the
original code is not released) that bootstraps its map only from stereo matches:
at the native width the front pair starts on every sequence, while the side pair's
initial map stays empty, even with stereo matching allowed across the whole image,
and tracking never starts. At \SI{118}{\degree}, OpenMAVIS started on 6 of 6 sequences with the front pair and on 0 of 6 with the side pair. Whether a rig needs overlap therefore depends on the
estimator: it is insurance for one and, for one implementation's stereo-only
initialiser, a precondition. On ADT, which crops both cameras, we cannot
separate overlap from field of view. As on the G2, OpenMAVIS starts only while the cameras overlap (8 of 8 recordings at full width and at \SI{128}{\degree}, none at \SI{70}{\degree}). 

\section{The Rest of the Specification Sheet}
\label{sec:designspace}

\subsection{Synchronisation costs accuracy under every tracker}
A camera-to-IMU offset raises error under every tracker, and the cost grows with the
offset (Fig.~\ref{fig:designspace}b). On the slow sequence, \SI{5}{\milli\second} raises
RTE 1.5 to 2.3 times; at \SI{20}{\milli\second} OKVIS2 and Basalt degrade four- to
sixfold and OpenVINS loses tracking. Low light is less forgiving: \SI{1}{\milli\second}
already costs about 1.3 times, and \SI{5}{\milli\second} loses all three trackers. The
cost holds beyond the sweep sequences, with \SI{5}{\milli\second} worse on all seven
under every tracker, and is smaller on ADT (Table~\ref{tab:headline7}). We pool within a device, because
ADT's unperturbed error is 3.0 times lower under OKVIS2 and 7.5 under Basalt, which raises its ratios. The
ADT \SI{5}{\milli\second} cell pools Basalt, worse on 7 of 8 recordings, with OKVIS2, beyond its spread on only 4 of 8,
short of the 7 of 8 our plan required.

The G2 recording itself carries a residual camera-to-IMU offset of 2 to
\SI{3}{\milli\second} beyond the dataset's own corrections~\cite{monado,msdrepo}: every
tracker's error is lowest with the camera clock about \SI{3}{\milli\second} earlier, a
\SI{-2}{\milli\second} correction lowers RTE by about \SI{40}{\percent} on five sequences held out from its choice (Table~\ref{tab:pooled}), and OpenVINS's online estimate agrees. Positive offsets in
Fig.~\ref{fig:designspace}b therefore sit 2 to \SI{3}{\milli\second} further from alignment than their labels.

A one-frame camera-to-camera offset also raises error under every tracker
(Fig.~\ref{fig:designspace}c), more on slow motion (1.5 to 3.3 times) than on fast (1.1
to 1.3 times), and on all six G2 sequences (Table~\ref{tab:headline7}). On ADT the cost
is larger still: the shift is worse on every recording under all three trackers and
raises RTE roughly five- to sixfold under OKVIS2 and Basalt.

\begin{table}[t]
\centering
\caption{Synchronisation and frame-rate costs on every sequence (\SI{15}{\hertz}: RTE over \SI{0.4}{\second}). Worse: sequences lost or with RTE raised beyond the tracker's repeat spread (OKVIS2: \SI{9.2}{\percent} on the G2, \SI{11.7}{\percent} on ADT). RTE ratio: to the unperturbed run. Lost: sequences lost.}
\label{tab:headline7}
\setlength{\tabcolsep}{2.5pt}
\footnotesize
\begin{tabular}{llcccc}
\toprule
 & & & \multicolumn{2}{c}{RTE ratio} & \\
\cmidrule(lr){4-5}
Perturbation & Tracker & Worse & Median & Range & Lost \\
\midrule
\multicolumn{6}{@{}l}{\emph{G2, Reverb headset}} \\
Cam--IMU \SI{5}{\milli\second} & OKVIS2 & 7/7 & 2.16 & 1.53--2.60 & 2 \\
 & OpenVINS & 7/7 & 1.88 & 1.49--2.28 & 5 \\
 & Basalt & 7/7 & 2.37 & 2.08--2.63 & 3 \\
\addlinespace[3pt]
Cam--cam 1 frame & OKVIS2 & 6/6 & 1.42 & 1.11--2.62 & 2 \\
 & OpenVINS & 6/6 & 1.28 & 1.20--1.47 & 1 \\
 & Basalt & 6/6 & 1.33 & 1.17--3.32 & 0 \\
\addlinespace[3pt]
Frame rate \SI{15}{\hertz} & OKVIS2 & 0/6 & 0.99 & 0.90--1.02 & 0 \\
 & OpenVINS & 5/6 & 1.18 & 0.99--1.31 & 1 \\
 & Basalt & 5/6 & 1.19 & 0.99--1.41 & 0 \\
\midrule
\multicolumn{6}{l}{\emph{ADT, Aria glasses}} \\
Cam--IMU \SI{5}{\milli\second} & OKVIS2 & 4/8 & 1.10 & 0.95--1.28 & 0 \\
 & OpenVINS & 6/7 & 1.06 & 0.89--1.15 & 0 \\
 & Basalt & 7/8 & 1.36 & 0.31--2.27 & 0 \\
\addlinespace[3pt]
Cam--cam 1 frame & OKVIS2 & 8/8 & 6.43 & 5.66--7.56 & 0 \\
 & OpenVINS & 7/7 & 1.98 & 1.76--2.40 & 0 \\
 & Basalt & 8/8 & 5.10 & 1.28--9.55 & 0 \\
\addlinespace[3pt]
Frame rate \SI{15}{\hertz} & OKVIS2 & 0/8 & 0.99 & 0.87--1.08 & 0 \\
 & OpenVINS & 1/7 & 0.89 & 0.85--0.97 & 1 \\
 & Basalt & 2/8 & 0.92 & 0.62--1.06 & 0 \\
\bottomrule
\end{tabular}
\end{table}

\begin{table}[t]
\caption{RTE ratio to the run without the step, G2, slow / low-light sequence, median of three seeds (Sec.~\ref{sec:perturbations}). Lens rows: ratio to the plain \SI{70}{\degree} crop (lost/total).}
\label{tab:realism}
\centering
\footnotesize
\setlength{\tabcolsep}{3pt}
\begin{tabular}{@{}lccc@{}}
\toprule
Step & OKVIS2 & OpenVINS & Basalt \\
\midrule
Bias drift $50\times$, matched model & 1.37 / lost & 1.20 / 1.25 & 0.85 / 0.94 \\
Bias model only, no drift & 1.41 / lost & 1.22 / 1.14 & 0.84 / 0.93 \\
Bias drift, default model & lost / lost & 1.38 / lost & 2.82 / lost \\
\addlinespace[3pt]
Peak SNR 16 & 1.26 / 1.11 & 0.94 / 0.99 & 1.18 / 1.00 \\
Peak SNR 8 & 1.69 / 1.17 & 1.05 / 1.02 & 2.29 / 1.00 \\
Peak SNR 4 & 2.43 / lost & 1.72 / lost & lost / lost \\
\addlinespace[3pt]
Lens edge \SI{50}{\percent} & 1.01 (0/6) & 1.33 (1/4) & 1.00 (0/7) \\
Lens edge \SI{25}{\percent} & 1.08 (1/6) & 2.11 (3/4) & 1.02 (0/7) \\
\bottomrule
\end{tabular}
\end{table}
\subsection{Frame rate, noise and resolution depend on the tracker}
\label{sec:sweeps}
For frame rate
(Fig.~\ref{fig:designspace}d), on slow motion OKVIS2 is unaffected down to
\SI{5}{\hertz}, Basalt degrades moderately and OpenVINS loses tracking below
\SI{10}{\hertz}; fast head motion separates them further, with OKVIS2 holding at
\SI{15}{\hertz} but lost at \SI{10}{\hertz}, OpenVINS lost already at \SI{15}{\hertz},
and Basalt degrading gradually. For gyro noise, with each tracker's noise model matched
(Fig.~\ref{fig:designspace}e), OKVIS2 and OpenVINS degrade steadily and lose tracking in
low light from \SI{1e-2}{\radian\per\second\per\sqrt\hertz}, while Basalt shows no detectable change at \SI{1e-2}{} on the slow sequence and keeps tracking in low light up to \SI{1e-1}{}. A drifting gyro bias, injected on the G2 as a random walk and matched in the model, is tracked by all three (OKVIS2's bias estimate follows the injected walk, correlation at least 0.95 on every axis and seed), and Table~\ref{tab:realism} separates its three costs: with the model matched the drift costs OKVIS2 a bounded increase on the slow sequence and loses it in low light, the matched model alone with no drift costs the same, and the drift under the default model diverges OKVIS2 and loses OpenVINS in low light. A drifting part costs what its model costs, once the model says so. Resolution
(Fig.~\ref{fig:designspace}f) costs little for all three down to the G2's own
\SI{5.41}{px/\degree}, and below it the trackers diverge, OKVIS2 most sharply. This knee
is estimator-visible, measured by downsampling at native sensor noise. Sensor noise moves it (Table~\ref{tab:realism}): on the G2 the knee lies between a peak SNR of 8 and 4 under every tracker, Basalt paying most and earliest on the slow sequence and OpenVINS least, while low light, already at SNR 23, holds within 1.17 to SNR 8 and is lost at 4; ATE moves far more (OKVIS2 4.7 times at SNR 16).

\emph{Robustness of the approximations.} An approximation is only as good as the effects it omits are small, so we reintroduce three of them and measure the change (Table~\ref{tab:realism}).
\emph{Edge darkening.} The field-of-view crop omits the edge darkening of a narrow lens. On the sequences the plain crop tracks, restoring that edge darkening (Table~\ref{tab:realism}) leaves Basalt and OKVIS2 within a few percent of the plain crop and loses OpenVINS on most sequences at \SI{25}{\percent} corner illumination, and flat-fielding the crop changes no tracker beyond 0.91 to 1.09: the crop stands in for a lens under two trackers and not under OpenVINS.
\emph{Assumed pixel noise.} Injected sensor noise leaves each tracker's pixel-noise setting unchanged, so the degradation above could be an artefact of that mismatch rather than of the image. It is not: doubling the trackers' pixel-noise settings changes these ratios by at most 0.14, so the knee is a property of the degraded image.
\emph{Pixel size.} Area-averaging $N$ pixels with independent noise keeps the signal and divides the noise standard deviation by $\sqrt{N}$, so an averaged pixel has the SNR a larger photosite gains by collecting more light, and downsampling under injected noise tests whether fewer, larger pixels help in low light. On the Index the same noise at peak SNR 8 loses OKVIS2 and OpenVINS at native resolution yet, followed by downsampling to \SI{3.53}{px/\degree}, leaves them at 1.74 and 1.32 times: once light is short, fewer, larger pixels beat more, smaller ones, a direction that survives the assumed transfer function (gamma 2.2; the control at 1.0 moves OKVIS2 from 2.05 to 3.15 times at \SI{5.41}{px/\degree}) though its size does not. We claim the direction of this effect, not its size.

\subsection{What a compute budget buys}
\label{sec:compute}

\begin{figure}[!tb]
\centering
\includegraphics[width=0.80\columnwidth]{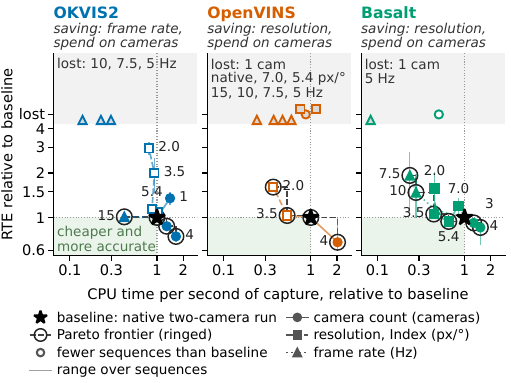}
\caption{Accuracy against compute for three levers: camera count and frame rate on the G2, resolution on the Index.
Each point is median RTE and CPU time per second of capture, relative to the same tracker's two-camera native run (G2 at \SI{30}{\hertz}; the Index at \SI{54}{\hertz}), over MGO01--06 for camera count (OKVIS2's CPU on MGO01 and MGO06 only; OpenVINS's from identical-configuration reruns), MGO05 and MGO13 for frame rate, and MIO05 and MIO06 for resolution. The dashed line is the Pareto frontier. OpenVINS's resolution ratios rest on MIO05, as its native Index run is lost on MIO06.}
\label{fig:pareto}
\end{figure}

Compute cost differs by an order of magnitude across the trackers, from about 10
user CPU-seconds per second of capture for OKVIS2 and 6 for Basalt to under 1 for OpenVINS,
so a budget sized for one tracker says little about another. The cheapest saving also
depends on the tracker (Fig.~\ref{fig:pareto}, Table~\ref{tab:compute}). For OKVIS2 it
is frame rate: \SI{15}{\hertz} leaves error unchanged at less than half the CPU, and CPU
keeps falling at lower rates. For OpenVINS it is resolution: \SI{3.53}{px/\degree}
roughly halves CPU at unchanged error on the easier Index sequence, whereas halving its
frame rate loses tracking on fast motion, and four cameras give it 0.68 times the error for 2.03 times the CPU. We report medians over repeats.

\begin{table}[t]
\caption{Sensor-to-processor bandwidth (width $\times$ height $\times$ frame rate $\times$ cameras, 8-bit mono), and CPU time per second of capture and peak
memory of the largest process, as ratios to each tracker's two-camera native run
(\SI{30}{\hertz}; the Index's at \SI{54}{\hertz}), medians over sequences.}
\label{tab:compute}
\centering
\footnotesize
\setlength{\tabcolsep}{3pt}
\begin{tabular}{@{}lrll@{}}
\toprule
 & & \multicolumn{2}{c}{OKVIS2 / OpenVINS / Basalt} \\
\cmidrule(l){3-4}
Configuration & \si{\mega\bit\per\second} & CPU & Peak memory \\
\midrule
G2, two cameras, \SI{30}{\hertz} & 147.5 & 1 & 1 \\
G2, two cameras, \SI{15}{\hertz} & 73.7 & 0.42/0.60/0.46 & 0.89/1.05/0.99 \\
Index, \SI{3.53}{px/\degree} & 153.9 & 0.94/0.54/0.44 & 0.82/0.95/0.72 \\
\bottomrule
\end{tabular}
\end{table}

\begin{table}[t]
\caption{One step per entry on each device: median RTE ratio to the unperturbed run. Pooled: geometric mean of OKVIS2 and Basalt within a device; a lost median makes the cell lost. Sequences: all, the slow sweep sequences, or the held-out $-2$\,ms set. Gyro: white-noise density in \si{\radian\per\second\per\sqrt\hertz}. Resolution $\times0.44$: \SI{3.53}{px/\degree} on the Index, \SI{1.87}{px/\degree} on ADT. ADT records two cameras (n/a).}
\label{tab:pooled}
\centering
\footnotesize
\setlength{\tabcolsep}{2pt}
\begin{tabular}{@{}llrrrr@{}}
\toprule
 & & \multicolumn{2}{c}{G2} & \multicolumn{2}{c}{ADT} \\
\cmidrule(lr){3-4}\cmidrule(l){5-6}
Step & Sequences & Pooled & OpenVINS & Pooled & OpenVINS \\
\midrule
Cam--IMU \SI{5}{\milli\second} & all & 2.26 & 1.88 & 1.22 & 1.06 \\
Cam--IMU \SI{20}{\milli\second} & sweep & 5.10 & lost & 3.92 & lost \\
Cam--cam 1 frame & all & 1.37 & 1.28 & 5.73 & 1.98 \\
\midrule
Frame rate \SI{15}{\hertz} & all & 1.08 & 1.18 & 0.95 & 0.89 \\
Frame rate \SI{5}{\hertz} & sweep & 1.11 & lost & 0.97 & 1.13 \\
\midrule
Gyro \SI{1e-2}{} & sweep & 1.31 & 1.71 & lost & 3.68 \\
Resolution $\times0.44$ & sweep & 1.45 & 1.03 & 2.49 & 2.37 \\
Field of view \SI{70}{\degree} & all & 1.33 & 1.28 & 1.49 & 2.24 \\
Two to four cameras & all & 0.79 & 0.68 & n/a & n/a \\
$-2$\,ms correction & held out & 0.58 & 0.76 & 1.03 & 1.05 \\
\bottomrule
\end{tabular}
\end{table}

\section{Design Decisions}
\label{sec:decisions}This section reads the measurements above as answers to eight questions, stating each answer first
and then its evidence.  Table~\ref{tab:trees} condenses the answers into six
design questions, with ratios to each tracker's own unperturbed run and CPU as user time per
second of capture; values from cropped or downsampled images are marked $^\ast$.

\begin{table*}[t]
\caption{Six design questions. Each row is one question a designer asks first; the cells give the measured answer for
either reply, on the replay's estimator-visible evidence. CPU savings are medians over repeats (Sec.~\ref{sec:compute}); $^\ast$: cropped or downsampled images.}
\label{tab:trees}
\centering
\footnotesize
\setlength{\tabcolsep}{3pt}
\begin{tabular}{@{}>{\raggedright\arraybackslash}p{0.17\textwidth}>{\raggedright\arraybackslash}p{0.40\textwidth}>{\raggedright\arraybackslash}p{0.40\textwidth}@{}}
\toprule
Question & If yes & If no \\
\midrule
Do two cameras share a view? & Any tracker works. OKVIS2's overlapping pair is lost on only 1 of 7 sequences at \SI{70}{\degree}$^\ast$ & Keep a wide field of view or use Basalt; avoid OKVIS2 at narrow fields of view and stereo-only initialisers. At \SI{70}{\degree}$^\ast$ OKVIS2's side pair is lost on 7 of 7 sequences; OpenMAVIS's side pair starts on 0 of 6 even at the native width, and Basalt loses 0 of 32 runs \\ \midrule
Is head motion fast? & Keep \SI{30}{\hertz} unless the tracker is OKVIS2. OKVIS2 stays within its spread at \SI{15}{\hertz} on 6 of 6 G2 sequences, whereas at \SI{15}{\hertz} OpenVINS is lost and Basalt reaches 1.25 times on the fast sequence & \SI{15}{\hertz} suffices under all three. ADT medians are 0.99, 0.89 and 0.92 times the \SI{30}{\hertz} error \\ \midrule
Are camera and IMU clocks hardware-synchronised? & No error budget is needed once the timing is checked. Aria's documented offsets leave no residual & Estimate the offset online and budget for extra error in poor light. A \SI{2}{\milli\second} residual costs 1.6 to 2.0 times, and \SI{1}{\milli\second} later than recorded, 3 to \SI{4}{\milli\second} from the best offset, already costs 1.25 to 1.32 times \\ \midrule
Is the IMU a low-cost part? & Match the tracker's noise model to the part and test it on the device. G2, model matched: Basalt stays within \SI{10}{\percent} on both sweep sequences to \SI{1e-2}{\radian\per\second\per\sqrt\hertz} and \SI{25}{\percent} to \SI{3e-2}{}; OKVIS2 and OpenVINS stay within \SI{25}{\percent} only to \SI{3e-3}{} and are lost in low light at \SI{1e-2}{}. ADT: \SI{1e-2}{} loses Basalt on one of two recordings (Table~\ref{tab:pooled}). Bias drift is tracked once the model says so; unmatched it diverges OKVIS2 (Sec.~\ref{sec:designspace}) & A gyro quieter than \SI{1e-3}{} buys nothing: at \SI{1e-3}{} no tracker moves by more than \SI{9}{\percent} on the slow sequence \\ \midrule
Is compute the limit? & Cut frame rate under OKVIS2 and resolution under OpenVINS and Basalt. OKVIS2: \SI{15}{\hertz} gives 0.42 times the CPU, real-time mode 0.60 to 0.71 and a smaller estimator 0.55 to 0.70, both within its spread; OpenVINS: \SI{3.53}{px/\degree}$^\ast$ gives 0.54; Basalt: \SI{5.41}{px/\degree}$^\ast$ gives 0.66, or \SI{15}{\hertz} on slow motion 0.43 on ADT & Spend it on cameras where the tracker gains. A third and fourth camera give Basalt 0.92 and 0.86 times the error for 1.27 and 1.52 times the CPU, and four give OpenVINS 0.68 times the error for 2.03 times the CPU \\ \midrule
Is memory the limit? & Cut cameras and session length under OKVIS2 and resolution under Basalt; a smaller estimator saves none. Each OKVIS2 camera adds 232 to \SI{386}{\mega\byte} and each minute \SI{41}{\mega\byte}; \SI{3.53}{px/\degree}$^\ast$ lowers Basalt's peak to 0.72 times & OpenVINS has the smallest footprint. Its peak is at most \SI{304}{\mega\byte} \\
\bottomrule
\end{tabular}
\end{table*}
\emph{Double the accuracy.} No single specification entry halves median RTE on the G2; the largest gains come from correcting the G2's \SI{2}{\milli\second} residual and from adding cameras (Tables~\ref{tab:count} and~\ref{tab:pooled}).
\emph{Halve the compute.} Each tracker needs a different lever: frame rate for OKVIS2, resolution for OpenVINS and
Basalt (Sec.~\ref{sec:compute}, Table~\ref{tab:trees}); shrinking the estimator is free only under OKVIS2.
\emph{Halve the memory.} Cut cameras under OKVIS2 and resolution under Basalt (Table~\ref{tab:trees}).

\emph{The spec that hurts most} is synchronisation. A \SI{5}{\milli\second} camera-to-IMU offset loses all three
trackers in low light, on ADT one frame of camera-to-camera skew is the costliest step that neither pooled tracker
loses (Table~\ref{tab:pooled}).
\emph{Zero-cost cuts.} Resolution down to about \SI{5.4}{px/\degree}, \SI{15}{\hertz} under OKVIS2 or on slow head
motion, overlap at the native field of view, and OKVIS2's real-time mode cost no measurable accuracy.
\emph{Overspending.} Resolution above about \SI{5.4}{px/\degree}, a fourth camera under Basalt, and a gyro quieter
than \SI{1e-3}{} buy little.

\emph{Ideal specification.} Four hardware-synchronised cameras including an overlapping pair at a wide field of view,
camera-to-IMU alignment within \SI{1}{\milli\second}, \SI{30}{\hertz}, about \SI{5.4}{px/\degree}, and a gyro at
\SI{1e-3}{} or better.
\emph{A commodity device.} Two overlapping, synchronised cameras, as on the Aria glasses (\SI{150.7}{\degree},
\SI{4.25}{px/\degree}), serve slow head motion and tolerate \SI{15}{\hertz} and a modest resolution cut.
\emph{Chaining steps.} On the one combination we tested, single-step costs combine multiplicatively. For
\SI{15}{\hertz}, \SI{3.70}{px/\degree} and gyro \SI{1e-2}{} together on ADT, measured error over the product of
single-step ratios is 1.116 and 1.125 under OKVIS2 and 0.991 under Basalt (its other recording is lost), all within the preset factor of 1.25; OpenVINS gives 1.008 and 0.824.

\section{Limitations}
\label{sec:limitations}
Replay reproduces some axes exactly and approximates others. Camera count and arrangement use subsets of the four physical cameras, and the synchronisation axes deliver the same misalignment a badly synchronised rig would; these are the two entries we claim under every estimator. Field of view, resolution and inertial noise are approximated, each with the caveat given in Sec.~\ref{sec:perturbations}, so on those axes we locate the estimator-visible knee, not the physical part that reaches it.
The study uses two datasets but one primary rig: camera count and arrangement rest on the G2 alone and the resolution axis on the Index, and ADT, whose glasses carry two cameras, repeats the synchronisation, frame-rate, inertial-noise, resolution and field-of-view steps, its sweeps on two recordings of slow head motion. Camera count is varied together with
this rig's fixed extrinsics, so we cannot separate count from placement, although the four-camera gain holds against four different two-camera arrangements (Sec.~\ref{sec:arrangement}). The comparisons rest on two to eight sequences (Table~\ref{tab:headline7}), so they locate knees rather than estimate effects.

\section{Conclusion}
This study shows that replaying recorded data, one specification entry at a time
under several estimators, turns those choices into measured, estimator-visible
trade-offs. The protocol transfers: fix the recording, vary one entry, and check each estimator first. On the head-worn rig we studied, two answers hold under every tracker:
adding the rig's side cameras lowers translation error wherever the tracker completes, and synchronisation errors raise
it, whether between cameras and inertial sensor or by one frame between cameras. The remaining entries,
from overlap and frame rate to inertial noise, resolution and compute, depend on the estimator. Camera count and synchronisation are fixed at design time, when they cost least; the rest must be
co-designed with the software, and beyond the knees added capability stops paying off.

\section*{Acknowledgment}
Claude (Anthropic), an AI system, was used to assist in writing and verifying the experimental and analysis code
(Secs.~\ref{sec:design}--\ref{sec:designspace}), to plot Figs.~\ref{fig:designspace} and~\ref{fig:pareto}, and for language editing.
Every number is re-derived from the run logs by a script,
and the authors take full responsibility for the content.
The replay pipeline, the perturbation code and these analysis scripts will be released publicly, to support
reproduction and extension of the protocol.

\bibliographystyle{IEEEtran}
\bibliography{refs}

\end{document}